\documentclass[letterpaper]{article} 
\AddToHook{begindocument/before}{\RequirePackage{pdfpages}}
\AddToHook{enddocument}{\clearpage\includepdf[pages=-]{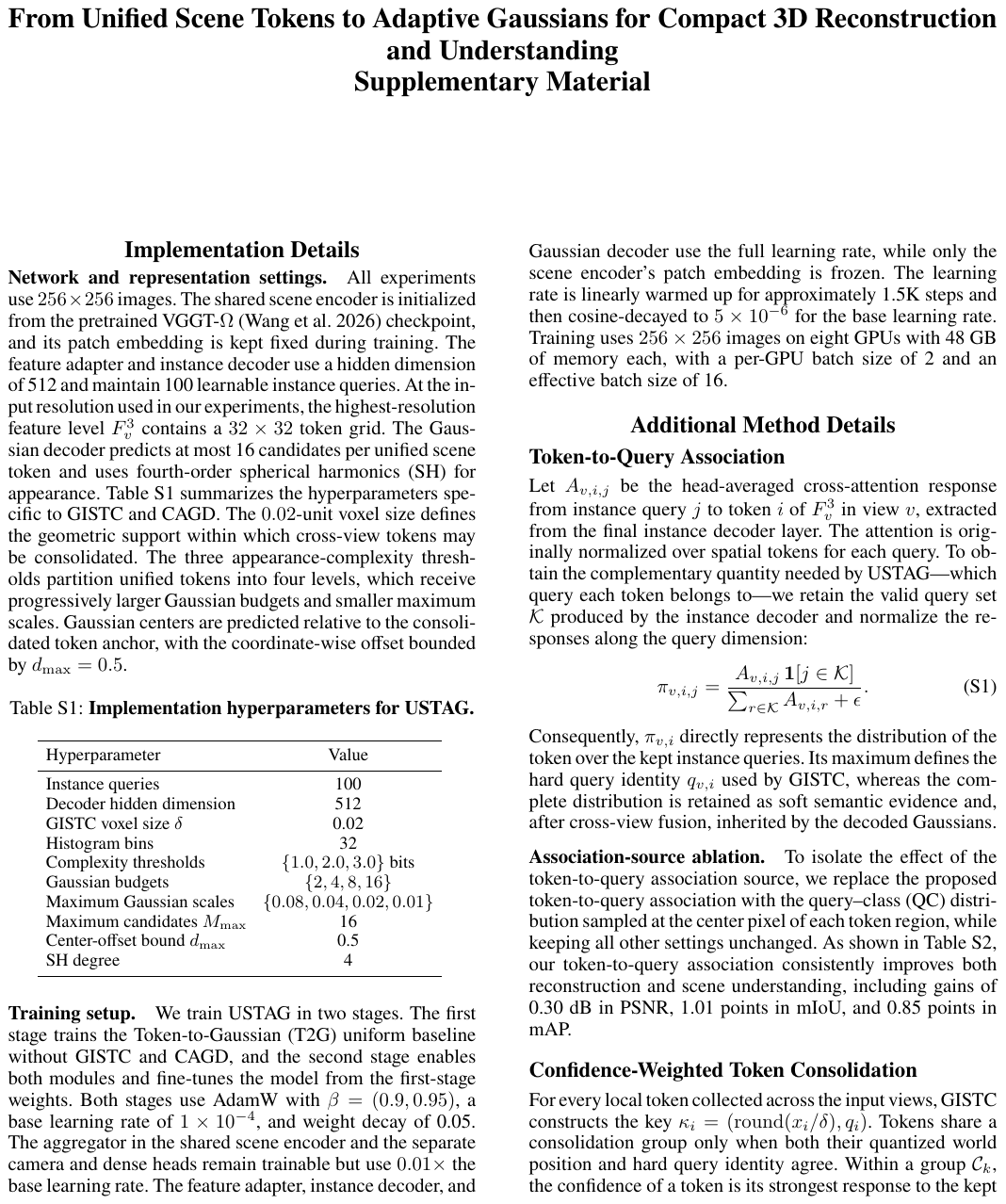}}
\PassOptionsToPackage{table}{xcolor}
\ifdefined\aaaipreprint
    \usepackage[draft]{aaai2027}  
\else
    \usepackage{aaai2027}  
\fi
\usepackage[hyphens]{url}  
\usepackage{graphicx} 
\usepackage{natbib}  
\usepackage{caption} 
\usepackage{algorithm}
\usepackage{algorithmic}

\usepackage{booktabs}
\usepackage{multirow}
\usepackage{amsmath}
\usepackage{amssymb}
\usepackage{array}
\usepackage{pifont}
\usepackage{dblfloatfix}
\newcommand{\cmark}{\textcolor{green!60!black}{\ding{51}}}
\newcommand{\xmark}{\textcolor{red}{\ding{55}}}

\definecolor{bestbg}{RGB}{248,206,204}
\definecolor{runnerbg}{RGB}{255,230,204}
\newcommand{\best}[1]{\cellcolor{bestbg}#1}
\newcommand{\runner}[1]{\cellcolor{runnerbg}#1}

\usepackage{newfloat}
\usepackage{listings}
\DeclareCaptionStyle{ruled}{labelfont=normalfont,labelsep=colon,strut=off} 
\floatstyle{ruled}
\newfloat{listing}{tb}{lst}{}
\floatname{listing}{Listing}

\title{From Unified Scene Tokens to Adaptive Gaussians for Compact 3D Reconstruction and Understanding}
\author{
    Renhe Zhang\textsuperscript{\rm 1},
    Jiabao Xu\textsuperscript{\rm 2},
    Jie Sun\textsuperscript{\rm 3},
    Lizhuang Ma\textsuperscript{\rm 1},
    Xin Tan\textsuperscript{\rm 1}\corresponding
}
\affiliations{
    \textsuperscript{\rm 1}School of Computer Science and Technology, East China Normal University, China\\
    \textsuperscript{\rm 2}Theory Lab, 2012 Labs, Huawei Technologies Co., Ltd., China\\
    \textsuperscript{\rm 3}Theory Lab, 2012 Labs, Huawei Technologies Co., Ltd., Hong Kong SAR, China\\
    52295901020@stu.ecnu.edu.cn, \{xujiabao3, j.sun\}@huawei.com, \{lzma, xtan\}@cs.ecnu.edu.cn
}

\begin{document}

\maketitle
\begin{abstract}
    Existing feed-forward methods for joint 3D reconstruction and scene understanding face a fundamental trade-off between representation compactness and reconstruction accuracy: pixel-wise predictions produce substantial cross-view Gaussian redundancy, while a small set of global queries imposes a fixed-capacity bottleneck that limits local detail and geometric fidelity. To address this trade-off, we propose USTAG, a feed-forward framework that maps \textbf{U}nified \textbf{S}cene \textbf{T}okens to \textbf{A}daptive \textbf{G}aussians for joint 3D reconstruction and scene understanding.
    We first construct local scene tokens and establish many-to-one associations from these tokens to instance queries, enabling each token to jointly encode local appearance, 3D geometry, and instance semantics. We then introduce token consolidation under joint geometric and instance constraints, which identifies and merges spatially proximate cross-view tokens with consistent instance identities into compact unified scene tokens. Finally, we propose complexity-aware adaptive Gaussian decoding, which generates Gaussians with adaptive numbers and scale ranges for each unified scene token according to regional complexity. This design reduces primitive redundancy in simple regions while preserving sufficient representational capacity in complex regions, yielding an adaptively compact 3D Gaussian representation that jointly supports novel-view synthesis, depth estimation, and instance-level scene understanding.
    Extensive experiments show that, using only approximately $7\%$ as many Gaussians as pixel-wise joint methods ($9\mathrm{K}$ vs.\ $131\mathrm{K}$), USTAG achieves comparable or superior overall performance on joint 3D reconstruction and scene understanding. Under equal or lower Gaussian budgets, USTAG also significantly outperforms existing query-based joint methods.
\end{abstract}

\section{Introduction}

3D Gaussian Splatting (3DGS)~\cite{3dgs} has been widely applied in robotics, virtual reality, and augmented reality~\cite{app1,app2,app3,zhu2026general,tong2024confusing}.
Recent feed-forward 3D Gaussian methods
~\cite{pixelsplat,mvsplat,noposplat,anysplat,tokengs,globalsplat}
directly predict scene representations from sparse multi-view images, avoiding the costly per-scene optimization of conventional 3DGS. Some methods further attach semantic or instance attributes to Gaussian primitives
~\cite{siu3r,uniforward,uni3r,c3g,s2gs}, enabling a shared representation for novel-view synthesis, depth estimation, and scene understanding. Existing approaches can be broadly divided into pixel-wise and compact query-based paradigms.

\begin{figure*}[!t]
    \centering
    \includegraphics[width=\textwidth]{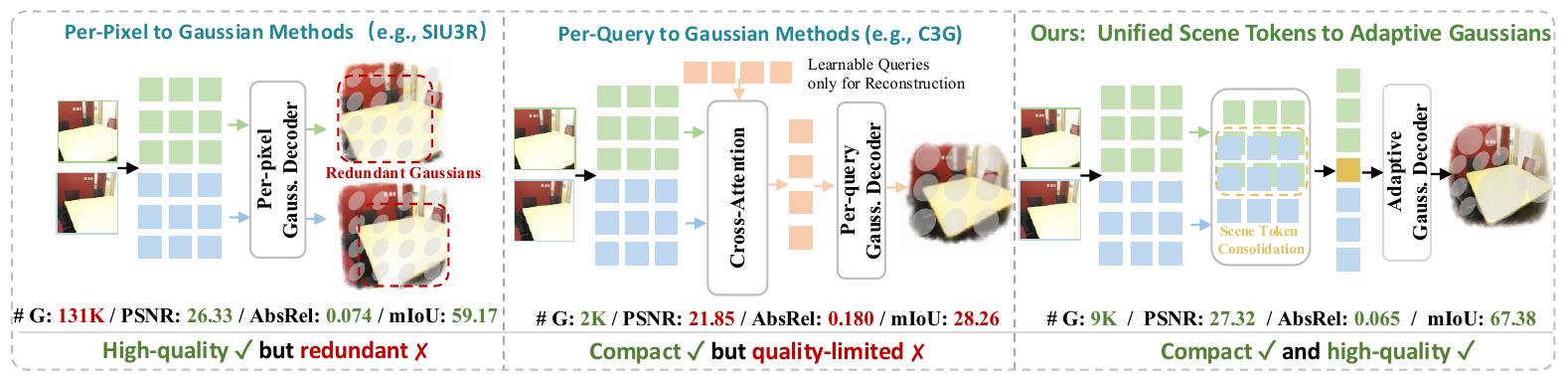}
    \caption{\textbf{Comparison of Gaussian generation paradigms.}
    Pixel-wise methods (left) preserve local details but introduce substantial cross-view redundancy and over-allocate primitives to simple regions. Query-based methods (middle) are compact but constrained by a fixed-capacity bottleneck. USTAG (right) consolidates redundant cross-view observations into unified scene tokens and adaptively allocates Gaussian capacity according to local complexity, yielding a compact yet high-quality representation.}
    \label{fig:intro}
\end{figure*}

Pixel-wise methods~\cite{pixelsplat,mvsplat,noposplat,siu3r,uni3r}
predict Gaussians at individual pixel locations, preserving local appearance and geometry and generally achieving strong reconstruction quality. However, as shown in Fig.~\ref{fig:intro} (left), repeated observations of the same 3D region generate redundant local representations and Gaussians, propagating token redundancy into primitive redundancy. Their approximately uniform decoding also assigns excessive primitives to simple regions such as flat tabletops. Consequently, the representation size remains coupled to input resolution and the number of views, while failing to adapt Gaussian capacity to local complexity. In joint reconstruction and understanding, storing semantic or instance attributes on every Gaussian further increases memory and rendering costs. 
Query-based methods~\cite{c3g,tokengs,globalsplat}
instead use a limited set of learnable queries to aggregate dense multi-view features and generate compact Gaussian representations. However, as illustrated in Fig.~\ref{fig:intro} (middle), rich local information must ultimately be encoded by a fixed number of global representation units. Since flat surfaces, object boundaries, thin structures, and high-frequency textures have markedly different representation requirements, a fixed query budget creates a capacity bottleneck, leading to degraded local details and geometric accuracy.

These paradigms suggest that compact scene modeling requires more than simply adjusting a global Gaussian budget. It must preserve local details, eliminate cross-view redundancy, and allocate Gaussian capacity according to local complexity. Motivated by this, we propose \textbf{USTAG}, a feed-forward framework for joint 3D reconstruction and scene understanding. It first constructs scene tokens that integrate appearance, predicted geometry, and instance responses, then consolidates cross-view observations of the same physical region before decoding and adaptively generates Gaussians from the unified tokens. Specifically, we introduce Geometry- and Instance-Constrained
Scene Token Consolidation (GISTC), which merges cross-view
tokens only when they are spatially proximate in 3D and
consistent in instance identity. This reduces redundant scene
representations before Gaussian generation while preventing
erroneous cross-object fusion. We further propose
Complexity-Aware Adaptive Gaussian Decoding (CAGD), which
jointly adapts the Gaussian count and scale range for each
unified scene token according to local visual complexity. Flat and low-texture regions receive fewer and larger Gaussians, whereas boundaries, thin structures, and high-frequency textures receive more and smaller primitives. Token consolidation therefore reduces representation-level redundancy, while adaptive decoding suppresses primitive-level redundancy. Experiments show that USTAG uses approximately 9K Gaussians on average, only about 7\% of those required by pixel-wise joint methods, while achieving comparable or superior overall performance. Under equal or lower Gaussian budgets, it also substantially outperforms query-based joint methods. 

Our main contributions are summarized as follows:
\begin{itemize}
    \item We propose USTAG, a compact feed-forward framework for joint 3D reconstruction and scene understanding. USTAG maps unified scene tokens to adaptive Gaussians, providing a shared representation for novel-view synthesis, depth estimation, and instance-level scene understanding.

    \item We introduce GISTC, which consolidates spatially proximate and instance-consistent cross-view tokens before Gaussian generation, reducing representation redundancy while preventing cross-object fusion.

    \item We propose CAGD, which adapts Gaussian counts and scale ranges to local visual complexity, removing unnecessary primitives from simple regions while preserving sufficient capacity for complex regions.

    \item Extensive experiments demonstrate that USTAG achieves the best trade-off between representation compactness and reconstruction quality among the compared methods, while maintaining competitive geometry and scene-understanding performance.
\end{itemize}

\section{Related Work}

\noindent\textbf{Pixel-Wise Feed-Forward 3D Gaussian Representations.}
Per-scene optimization methods~\cite{3dgs,nerf} rely on known camera poses and costly per-scene optimization. Pixel-wise feed-forward Gaussian methods such as pixelSplat~\cite{pixelsplat}, MVSplat~\cite{mvsplat}, and NoPoSplat~\cite{noposplat} directly predict renderable Gaussians from sparse views, but their Gaussian count scales with image resolution and the number of views, increasing storage and rendering costs. ZPressor~\cite{zpressor} alleviates this growth by compressing the information of support views into a few anchor views. Joint methods further attach semantic information: Uni3R~\cite{uni3r} and UniForward~\cite{uniforward} associate 2D semantic features with Gaussians, SIU3R~\cite{siu3r} introduces learnable queries over pixel-wise representations, and GroupForward~\cite{groupforward} learns instance embeddings that group Gaussians into cross-view consistent instances. SpatialSplat~\cite{spatialsplat} combines a dual-field semantic representation with a selective Gaussian mechanism that retains only essential primitives. Nevertheless, most existing joint methods still replicate Gaussians and their semantic attributes across multiple views, so that primitive redundancy in simple regions compounds with cross-view geometric and semantic redundancy, further increasing storage and rendering burdens.

\noindent\textbf{Non-Pixel-Wise and Compact Feed-Forward 3D Gaussian Representations.} 
To decouple the number of Gaussians from the number of input pixels, recent studies have begun exploring non-pixel-wise or compact feed-forward Gaussian representations. Query-based methods~\cite{c3g,globalsplat,tokengs} directly generate scene-level Gaussians from a limited number of queries, reducing the reliance on pixel-wise decoding at the source and substantially reducing the number of Gaussians and computational overhead. However, compressing multiple local observations into a fixed number of queries introduces an information bottleneck: the fixed capacity cannot adapt to the varying content complexity across regions, which often weakens high-frequency appearance details and leaves a noticeable gap in reconstruction fidelity and geometric accuracy compared with pixel-wise methods. SparseSplat~\cite{sparsesplat} samples Gaussians within each view according to per-pixel image entropy, adapting their density to local content. However, sampling is performed independently in each view, leaving cross-view redundancy unaddressed. Different from these methods, USTAG consolidates redundant cross-view observations into unified scene tokens before Gaussian decoding and then allocates Gaussian counts and scale ranges per region, so that the total number of Gaussians adapts to scene content and the Gaussians decoded from the same token share instance-level semantics.

\section{Methods}

\begin{figure*}[!t]
    \centering
    \includegraphics[width=0.9\textwidth]{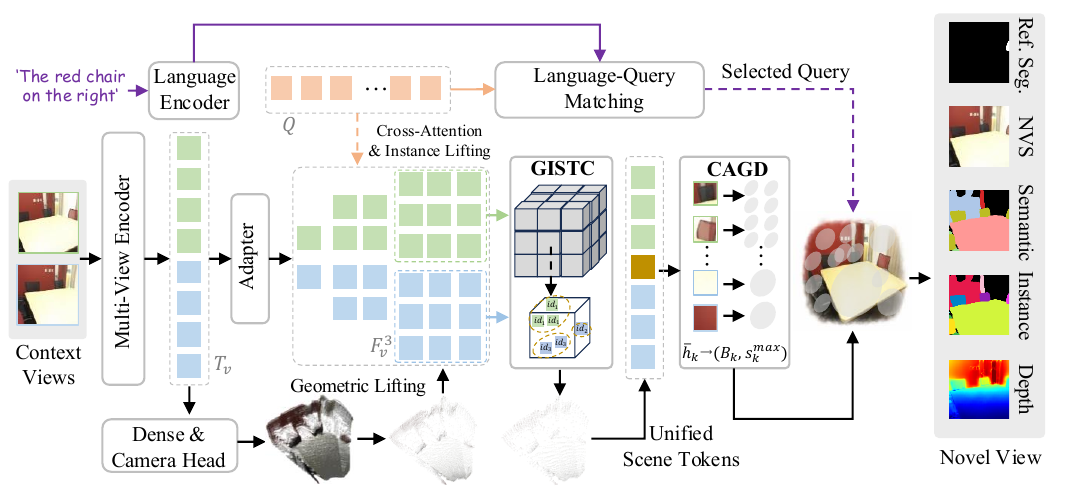}
    \caption{\textbf{Overview of USTAG.}}
    \label{fig:model}
\end{figure*}

\subsection{Overview}

Given \(V\) unposed RGB images \(\mathcal{I}=\{I_v\}_{v=1}^{V}\), USTAG predicts a set of Gaussians \(\mathcal{G}=\{g_n\}_{n=1}^{N_G}\), where each Gaussian \(g_n=(\mu_n,R_n,s_n,\alpha_n,H_n,\psi_n)\) consists of its center, rotation, anisotropic scale, opacity, spherical-harmonic appearance, and query--class response. As illustrated in Fig.~\ref{fig:model}, USTAG first constructs local scene tokens that integrate multi-view appearance, predicted geometry, and instance responses. It then consolidates spatially proximate and instance-consistent cross-view tokens into unified scene tokens, from which Gaussians are adaptively decoded according to local visual complexity.

\subsection{Local Scene Token Construction}
\label{sec:slot_construction}

\paragraph{Multi-view scene encoding.}
A shared scene encoder \cite{vggt-omega} jointly processes all input views and produces a cross-view-aware scene feature \(T_v\) for each view \(v\).
Depth and camera heads predict the dense depth map \(\hat D_v\)
and camera parameters \((\hat E_v,\hat K_v)\) from \(T_v\),
where \(\hat E_v\) and \(\hat K_v\) are the world-to-camera
extrinsic and intrinsic matrices. A feature adapter \cite{adapter} further converts
\(T_v\) into a multi-scale feature pyramid \(\{F_v^l\}_{l=1}^{3}\). The
instance decoder maintains \(Q=100\) learnable instance queries, indexed by
\(j\in\{1,\ldots,Q\}\), and refines them through query self-attention and
cross-attention with the multi-scale features of all input views \cite{mask2former}. By
aggregating cross-view evidence, the queries encode scene-level instance
information and predict query-class logits \(o_j\). We take the tokens from the highest-resolution feature map \(F_v^3\)
as local token features \(f_{v,i}=F_v^3[i]\in\mathbb{R}^{C}\), where \(i\)
indexes spatial locations. Each token corresponds to an image region \(\mathcal{R}_{v,i}\)
centered at \(\bar u_{v,i}\), and \(f_{v,i}\) serves as its learned visual
representation.

\paragraph{Instance-level semantic lifting.}
From the final decoder layer, we extract the head-averaged cross-attention
weights \(A_{v,i,j}\) from instance query \(j\) to spatial token \(i\) of
\(F_v^3\) in view \(v\), across all views. A larger \(A_{v,i,j}\) indicates
that query \(j\) attends more strongly to that token.
Let \(\mathcal{K}\) denote the valid queries retained by the instance decoder.
We convert the attention weights into a distribution describing which instance
query each token belongs to by collecting its responses as
\(m_{v,i}=[A_{v,i,j}]_{j\in\mathcal{K}}\) and normalizing them along the query
dimension:
\begin{equation}
    \pi_{v,i,j}
    =
    \frac{m_{v,i,j}}
    {\sum_{r\in\mathcal{K}}m_{v,i,r}+\epsilon},
    \qquad j\in\mathcal{K}.
    \label{eq:soft_query_response}
\end{equation}
Since the cross-attention of each query is a softmax over spatial tokens,
\(A_{v,i,j}\) can be viewed as the likelihood \(p(i\mid j)\) of token \(i\)
given query \(j\). Under a uniform prior over queries, Bayes' rule turns this
normalization along the query dimension into the posterior \(p(j\mid i)\),
i.e., the probability that the token belongs to query \(j\).
The query with the largest assignment weight defines the hard instance identity
\(q_{v,i}\). The hard identity is used to constrain subsequent consolidation,
while \(m_{v,i}\) is retained as the unnormalized representation of
\(\pi_{v,i}\) for cross-view fusion. Let
\(\rho_{j,c}=\operatorname{softmax}(o_j)_c\) be the class probability of query
\(j\). Combining \(\pi_{v,i,j}\) with \(\rho_{j,c}\) provides class-aware
evidence for semantic rendering.

\paragraph{Geometric lifting.}
The predicted geometry associates each token with an explicit world-space
anchor. Instead of back-projecting only the cell center, we back-project all
pixels in \(\mathcal{R}_{v,i}\) with valid predicted depths into the common
world coordinate system using \(\hat D_v\), \(\hat E_v\), and \(\hat K_v\), and
take the centroid of the resulting 3D points as the token position \(x_{v,i}\).
Region-centroid lifting is less sensitive to an individual depth
sample and better reflects the spatial support of a dense token. After
cross-view consolidation, the resulting token position serves as the reference
anchor from which the Gaussian decoder predicts relative center offsets.

\paragraph{Appearance-complexity encoding.}
To estimate the local capacity required for Gaussian decoding, we convert each
source region \(\mathcal{R}_{v,i}\) to grayscale and compute its normalized
32-bin intensity histogram \(p_{v,i,b}\). The appearance-complexity attribute is
defined as
\begin{equation}
    h_{v,i}
    =
    -\sum_{b=1}^{32}
    p_{v,i,b}\log_2(p_{v,i,b}+\epsilon),
    \label{eq:complexity_score}
\end{equation}
which increases with local intensity diversity and remains low for nearly
uniform regions. Each local scene token therefore comprises four attributes:
the world-space position \(x_{v,i}\), appearance complexity \(h_{v,i}\), learned
feature \(f_{v,i}\), and semantic information consisting of the token-to-query
distribution \(\pi_{v,i}\) and the shared query-class distributions
\(\{\rho_j\}_{j\in\mathcal{K}}\).

\subsection{Geometry- and Instance-Constrained Scene Token Consolidation}
\label{sec:token_consolidation}

Overlapping views often produce redundant local tokens for the same surface.
In this subsection, \(i\) indexes local tokens collected from all input views.
We consolidate tokens only when both their geometry and instance identity
agree, thereby avoiding incorrect merging across object boundaries. Specifically,
we quantize each token position as
\(\nu_i=\operatorname{round}(x_i/\delta)\), with \(\delta=0.02\), and pair it
with the hard query identity to form the key \(\kappa_i=(\nu_i,q_i)\). Tokens
sharing the same key constitute a consolidation group \(\mathcal{C}_k\), whose
shared hard query identity is denoted by \(q_k\). The
voxel size controls the compactness--detail trade-off, while the query identity
preserves instance boundaries. Although tokens in the same group refer to the
same scene region and instance, their observations may not be equally reliable
because of occlusion or boundary ambiguity. Instead of averaging them equally,
we use each token's strongest response among the retained queries as its fusion
confidence and normalize these scores within the group:
\begin{equation}
    c_i
    =
    \max_{j\in\mathcal{K}} A_{i,j},\quad
    w_i
    =
    \frac{\exp(c_i)}
    {\sum_{r\in\mathcal{C}_k}\exp(c_r)},\quad
    i\in\mathcal{C}_k.
    \label{eq:fusion_weights}
\end{equation}
Tokens with clearer instance support receive larger weights, reducing the
influence of uncertain observations. We use these weights to aggregate the
continuous token attributes, retaining \(m_i\) as the unnormalized semantic
response:
\begin{equation}
    \bar a_k
    =
    \sum_{i\in\mathcal{C}_k} w_i a_i,
    \qquad a\in\{f,x,h,m\}.
    \label{eq:token_aggregation}
\end{equation}
Normalizing \(\bar m_k\) over the retained queries gives the fused
token-to-query distribution \(\bar\pi_k\). The resulting unified scene token
contains the fused feature \(\bar f_k\), world-space position \(\bar x_k\), appearance
complexity \(\bar h_k\), and semantic information formed by \(\bar\pi_k\) and
the shared query-class distributions \(\{\rho_j\}_{j\in\mathcal{K}}\). Because consolidation precedes Gaussian
decoding, redundant observations share a single primitive budget.

\subsection{Complexity-Aware Adaptive Gaussian Decoding}
\label{sec:adaptive_decoding}

\paragraph{Complexity-aware capacity allocation.}
After consolidation, tokens still differ in local visual complexity. A fixed
Gaussian budget either wastes primitives on smooth regions or under-represents
fine structures. We therefore map \(\bar h_k\) to four complexity levels using
thresholds of \(1.0\), \(2.0\), and \(3.0\) bits. From low to high complexity,
the four levels allocate \(B_k=2,4,8,16\) Gaussians with maximum scales
\(s_k^{\max}=0.08,0.04,0.02,0.01\), respectively. Thus, simple regions use
fewer, broader Gaussians, while detailed regions use more, finer Gaussians.

\paragraph{Adaptive parameter decoding.}
A shared decoder predicts \(M_{\max}=16\) Gaussian candidates and their gate
logits from \(\bar f_k\). To produce \(B_k\) outputs, we divide the candidates
into \(B_k\) equally sized blocks and use softmax-normalized gates to combine
each block into one Gaussian. This allows a single decoder to generate
different numbers of Gaussians without separate prediction heads. Offsets,
rotations, and appearance are combined by weighted averaging, while scale and
opacity are handled in log and transmittance spaces, respectively. Each
Gaussian center is predicted as a bounded offset from the consolidated token
position:
\begin{equation}
    \mu_{k,g}
    =\bar x_k+d_{\max}\tanh(\Delta\mu_{k,g}),
    \label{eq:final_gaussian_geometry}
\end{equation}
where \(d_{\max}=0.5\) is the fixed upper bound on the center-offset magnitude along
each coordinate. Its scale is bounded by \(s_k^{\max}\). Rotation uses a continuous 6D
representation, opacity is obtained by a sigmoid, and the spherical-harmonic
coefficients model appearance and view-dependent effects.

\paragraph{Semantic inheritance.}
All Gaussians decoded from token \(k\) inherit its instance and class information:
\begin{equation}
    \psi_{k,g,j,c}=\bar\pi_{k,j}\rho_{j,c},\quad
    g=1,\ldots,B_k.
    \label{eq:semantic_inheritance}
\end{equation}
Here \(q_k\) provides the shared instance identity and \(\psi_{k,g}\) provides
class-aware evidence for semantic rendering. This inheritance avoids independently
predicting a semantic feature for each Gaussian.

\subsection{Language-Guided 3D Referring Segmentation}
\label{sec:referring_segmentation}

Following SIU3R~\cite{siu3r}, we perform referring segmentation by matching the CLIP-encoded~\cite{clip} referring expression against the shared instance queries. At inference, the highest-scoring query is propagated to the decoded Gaussians through their soft query associations, rendering the target mask in both input and novel views. This language module is trained separately with the pretrained reconstruction and panoptic branches frozen; details are provided in the supplementary material.

\begin{table*}[!t]
    \centering
    \scriptsize
    \setlength{\tabcolsep}{3.2pt}
    
    \resizebox{\textwidth}{!}{
    \begin{tabular}{llccc|cc|ccc|*{3}{>{\centering\arraybackslash}p{3.6em}}}
    \toprule
    \multirow{3}{*}{Method} 
    & \multirow{3}{*}{Venue}
    & \multirow{3}{*}{\#Gauss}
    & \multirow{3}{*}{PF}
    & \multirow{3}{*}{IF}
    & \multicolumn{5}{c|}{\textbf{3D Reconstruction}} 
    & \multicolumn{3}{c}{\textbf{Scene Understanding}} \\
    \cmidrule(lr){6-10} \cmidrule(lr){11-13}
    & & & & 
    & \multicolumn{2}{c|}{Depth Estimation} 
    & \multicolumn{3}{c|}{Novel View Synthesis} 
    & \multicolumn{3}{c}{Semantic / Instance / Panoptic} \\
    \cmidrule(lr){6-7} \cmidrule(lr){8-10} \cmidrule(lr){11-13}
    & & & & 
    & AbsRel$\downarrow$ & RMSE$\downarrow$
    & PSNR$\uparrow$ & SSIM$\uparrow$ & LPIPS$\downarrow$
    & mIoU$\uparrow$ & mAP$\uparrow$ & PQ$\uparrow$ \\
    \midrule
    $\dagger$ pixelSplat & CVPR'24 & 131K & \xmark & \xmark & 0.210 & 0.463 & 24.38 & 0.793 & 0.263 & -- & -- & -- \\
    $\dagger$ MVSplat   & ECCV'24 & 131K & \xmark & \xmark & 0.183 & 0.415 & 23.53 & 0.782 & 0.233 & -- & -- & -- \\
    $\dagger$ NoPoSplat & ICLR'25 & 131K & \cmark & \xmark & 0.122 & 0.296 & 25.25 & 0.800 & \runner{0.219} & -- & -- & -- \\
    $\dagger$ TokenGS & CVPR'26 & 66K & \xmark & \xmark & 0.141 & 0.341 & 26.18 & 0.818 & 0.255 & -- & -- & -- \\
    $\dagger$ GlobalSplat & ECCV'26 & 32K & \xmark & \xmark & 0.171 & 0.388 & 26.27 & 0.820 & 0.248 & -- & -- & -- \\
    \midrule
    $\ddagger$ Mask2Former & CVPR'22 & -- & -- & -- & -- & -- & -- & -- & -- & 54.78 & 20.19 & 58.99 \\
    $\ddagger$ LSeg       & ICLR'22 & -- & -- & -- & -- & -- & -- & -- & -- & 40.97 & -- & -- \\
    \midrule
    $\star$ LSM    & NeurIPS'24 & 131K & \cmark & \cmark & \best{0.065} & \runner{0.190} & 23.78 & 0.787 & 0.292 & 40.60 & -- & -- \\
    $\star$ SIU3R  & NeurIPS'25 & 131K & \cmark & \xmark & \runner{0.074} & 0.208 & 26.33 & \runner{0.831} & \best{0.192} & 59.17 & 27.79 & 65.69 \\
    $\star$ Uni3R  & CVPR'26 & 131K & \cmark & \xmark & 0.148 & 0.362 & 25.02 & 0.782 & 0.225 & 42.01 & -- & -- \\
    $\star$ C3G    & CVPR'26 & \best{2K}   & \cmark & \cmark & 0.180 & 0.407 & 21.85 & 0.701 & 0.323 & 28.26 & -- & -- \\
    \midrule
    $\star$ \textbf{Ours} & -- & \best{$\sim$2K} & \cmark & \cmark
    & 0.114 & 0.295 & \runner{26.52} & 0.830 & 0.274
    & \runner{65.85} & \runner{30.99} & \runner{69.52} \\
    $\star$ \textbf{Ours} & -- & \runner{$\sim$9K} & \cmark & \cmark
    & \best{0.065} & \best{0.186} & \best{27.32} & \best{0.852} & 0.236
    & \best{67.38} & \best{33.82} & \best{70.69} \\
    \bottomrule
    \end{tabular}
    }
    \caption{\textbf{Quantitative comparisons.} 
    ``$\dagger$'', ``$\ddagger$'' and ``$\star$'' denote reconstruction-only, understanding-only, and simultaneous scene understanding and 3D reconstruction methods, respectively. 
    PF~/~IF: pose-free~/~intrinsic-free.
    The \colorbox{bestbg}{\strut best} and \colorbox{runnerbg}{\strut runner-up} results are highlighted in red and orange.}
    \label{tab:quantitative}
\end{table*}

\subsection{Training Objectives}
\label{sec:training_objectives}

The base USTAG model is jointly optimized with rendering, instance-semantic, and geometry
supervision.

\paragraph{Rendering supervision.}
For all training views, the rendering loss combines pixel, perceptual, and
structural similarity terms:
\(\mathcal{L}_{\mathrm{render}}=2\mathcal{L}_{\mathrm{mse}}
+\mathcal{L}_{\mathrm{lpips}}
+\mathcal{L}_{\mathrm{ssim}}\).

\paragraph{Instance-semantic supervision.}
After bipartite matching \cite{hm} between predicted queries and ground-truth segments,
we supervise query classification and mask prediction using
\(\mathcal{L}_{\mathrm{sem}}=\mathcal{L}_{\mathrm{cls}}
+\mathcal{L}_{\mathrm{bce}}+\mathcal{L}_{\mathrm{dice}}\).
Through semantic inheritance, this query-level supervision is shared by the
decoded Gaussians.

\paragraph{Geometry distillation.}
Because camera parameters and depth are unavailable as input, a frozen
geometry teacher supervises the predicted depth \(\hat D\) and pose encoding
\(\hat p\). We further align \(\hat D\) with the depth \(D^{\mathrm{GS}}\)
rendered from the predicted Gaussians. The resulting loss is
\(\mathcal{L}_{\mathrm{geo}}=\mathcal{L}_{\mathrm{mse}}(\hat D,D^T)
+10\mathcal{L}_{\mathrm{huber}}(\hat p,p^T)
+0.1\mathcal{L}_{\mathrm{mse}}(D^{\mathrm{GS}},\hat D)\).

\paragraph{Overall objectives.}
The base USTAG objective is
\begin{equation}
    \mathcal{L}_{\mathrm{base}}
    =\mathcal{L}_{\mathrm{render}}
    +0.05\mathcal{L}_{\mathrm{sem}}
    +\mathcal{L}_{\mathrm{geo}}.
    \label{eq:total_loss}
\end{equation}
During language adaptation, only the cross-entropy matching loss
\(\mathcal{L}_{\mathrm{ref}}\) is optimized.

\section{Experiments}

\subsection{Experimental Setup}

\noindent\textbf{Implementation Details.}
We use ScanNet~\cite{scannet}, following the preprocessing and data split of SIU3R~\cite{siu3r}, and train and evaluate all models at a resolution of $256\times256$. We train USTAG in two stages. In the first stage, we train the 32K Token-to-Gaussian (T2G) uniform baseline without GISTC and CAGD; in the second stage, we enable both modules and fine-tune the model from the first-stage weights. Both stages are trained on 8 GPUs with 48 GB of memory each, with a global batch size of 16, using AdamW and cosine learning-rate decay.

\noindent\textbf{Baselines.}
We compare our method with three categories of representative approaches:
1) sparse-view 3D reconstruction methods, including pixelSplat~\cite{pixelsplat}, MVSplat~\cite{mvsplat}, NoPoSplat~\cite{noposplat}, TokenGS~\cite{tokengs}, and GlobalSplat~\cite{globalsplat};
2) scene understanding methods, including Mask2Former~\cite{mask2former} and LSeg~\cite{lseg};
and 3) joint scene understanding and 3D reconstruction methods, including LSM~\cite{lsm}, SIU3R~\cite{siu3r}, C3G~\cite{c3g}, and Uni3R~\cite{uni3r}.
We fine-tune all applicable baselines from their official weights following their original training procedures, and evaluate them under the same data split, input resolution, and evaluation protocol.

\noindent\textbf{Evaluation Metrics.}
Following SIU3R~\cite{siu3r}, we evaluate 3D reconstruction in terms of depth estimation and novel-view synthesis, using AbsRel and RMSE for the former and PSNR, SSIM, and LPIPS for the latter. For scene understanding, we report mIoU, mAP, and PQ for semantic, instance, and panoptic segmentation, respectively.

\subsection{Main Results}
\noindent\textbf{Quantitative Results.} 
Table~\ref{tab:quantitative} reports the quantitative results on ScanNet.
With only 9K Gaussians on average, USTAG obtains the best PSNR, SSIM, and
RMSE while tying for the best AbsRel. Compared with SIU3R~\cite{siu3r}, it
improves PSNR, SSIM, mIoU, mAP, and PQ by 0.99 dB, 0.021, 8.21, 6.03,
and 5.00, respectively, using 92.9\% fewer Gaussians. Under the same 2K budget, our variant also outperforms
C3G~\cite{c3g} by 4.67 dB in PSNR, 0.129 in SSIM, and 37.59 mIoU points,
demonstrating a favorable balance among compactness, reconstruction, and
scene understanding. Table~\ref{tab:quantitative-multiview} further shows
that USTAG consistently outperforms SIU3R and C3G across all reported metrics
under both 4- and 8-view inputs, while remaining stable as the view count
increases. Table~\ref{tab:efficiency} further shows that USTAG consistently
achieves more compact scene representations and higher rendering efficiency
than SIU3R across different numbers of input views, while maintaining
comparable inference time. Table~\ref{tab:referring-segmentation} additionally
reports 3D referring segmentation performance against LSM, Uni3R, and SIU3R
using referring mIoU.

\begin{table}[!htbp]
    \centering
    \scriptsize
    \setlength{\tabcolsep}{3.2pt}
    
    \resizebox{\columnwidth}{!}{
    \begin{tabular}{clcccc}
    \toprule
    Views & Method & AbsRel$\downarrow$ & PSNR$\uparrow$ & SSIM$\uparrow$ & mIoU$\uparrow$ \\
    \midrule
    \multirow{3}{*}{4}
    & SIU3R  & \runner{0.074} & \runner{25.56} & \runner{0.813} & \runner{53.94} \\
    & C3G    & 0.185 & 20.82 & 0.677 & 28.35 \\
    & \textbf{Ours} & \best{0.052} & \best{26.88} & \best{0.841} & \best{67.76} \\
    \midrule
    \multirow{3}{*}{8}
    & SIU3R  & \runner{0.075} & \runner{25.39} & \runner{0.807} & \runner{52.47} \\
    & C3G    & 0.186 & 20.18 & 0.659 & 28.40 \\
    & \textbf{Ours} & \best{0.046} & \best{26.70} & \best{0.835} & \best{68.46} \\
    \bottomrule
    \end{tabular}
    }
    \caption{\textbf{Comparison under 4-view and 8-view inputs.}}
    \label{tab:quantitative-multiview}
\end{table}

\begin{table}[!htbp]
    \centering
    \scriptsize
    \setlength{\tabcolsep}{3.2pt}
    
    \resizebox{\columnwidth}{!}{
    \begin{tabular}{clcccc}
    \toprule
    Views & Method & \#Gauss & Infer.$\downarrow$ & Storage$\downarrow$ & Render~FPS$\uparrow$ \\
    \midrule
    \multirow{2}{*}{2}
    & SIU3R & 131K & 113\,ms & 120.0\,MB & 248 \\
    & \textbf{Ours} & $\sim$9K & 144\,ms & 9.6\,MB & 490 \\
    \midrule
    \multirow{2}{*}{4}
    & SIU3R & 262K & 193\,ms & 297.2\,MB & 118 \\
    & \textbf{Ours} & $\sim$33K & 195\,ms & 19.5\,MB & 399 \\
    \midrule
    \multirow{2}{*}{8}
    & SIU3R & 524K & 356\,ms & 568.5\,MB & 85 \\
    & \textbf{Ours} & $\sim$50K & 343\,ms & 29.5\,MB & 402 \\
    \bottomrule
    \end{tabular}
    }
    \caption{\textbf{Efficiency comparison under 2-/4-/8-view inputs.}}
    \label{tab:efficiency}
\end{table}

\begin{table}[!htbp]
    \centering
    \footnotesize
    
    \begin{tabular*}{\columnwidth}{@{\extracolsep{\fill}}lcccc@{}}
    \toprule
    Method & LSM & Uni3R & SIU3R & \textbf{Ours} \\
    \midrule
    Referring mIoU$\uparrow$ & 19.03 & 21.16 & 49.73 & 52.45 \\
    \bottomrule
    \end{tabular*}
    \caption{\textbf{3D referring segmentation results on ScanNet.}}
    \label{tab:referring-segmentation}
\end{table}

\noindent\textbf{Zero-Shot Generalization.} 
Table~\ref{tab:quantitative-scannetpp} evaluates zero-shot transfer from
ScanNet to ScanNet++~\cite{scannet++}. Without fine-tuning, USTAG achieves
the best AbsRel, PSNR, SSIM, and mIoU while using less than one-third as many
Gaussians as GlobalSplat~\cite{globalsplat}, demonstrating strong
cross-dataset generalization across reconstruction and scene understanding.

\begin{table}[!htbp]
    \centering
    \scriptsize
    \setlength{\tabcolsep}{3.2pt}
    
    \resizebox{\columnwidth}{!}{
    \begin{tabular}{lccccc}
    \toprule
    Method & \#Gauss & AbsRel$\downarrow$ & PSNR$\uparrow$ & SSIM$\uparrow$ & mIoU$\uparrow$ \\
    \midrule
    pixelSplat & 131K & 0.252 & 27.07 & 0.860 & -- \\
    MVSplat   & 131K & 0.211 & 25.80 & 0.848 & -- \\
    NoPoSplat & 131K & 0.173 & 22.22 & 0.771 & -- \\
    TokenGS & 66K & 0.190 & 28.25 & 0.859 & -- \\
    GlobalSplat & 32K & 0.211 & \runner{28.68} & \runner{0.871} & -- \\
    \midrule
    LSM    & 131K & 0.131 & 20.65 & 0.763 & 23.30 \\
    SIU3R  & 131K & \runner{0.128} & 20.14 & 0.672 & \runner{29.10} \\
    C3G    & \best{2K} & 0.221 & 21.97 & 0.748 & 20.85 \\
    \midrule
    \textbf{Ours} & \runner{$\sim$9K} & \best{0.099} & \best{29.82} & \best{0.890} & \best{31.54} \\
    \bottomrule
    \end{tabular}
    }
    \caption{\textbf{Zero-shot test on ScanNet++.}}
    \label{tab:quantitative-scannetpp}
\end{table}

\begin{figure*}[!t]
    \centering
    \includegraphics[width=0.95\textwidth]{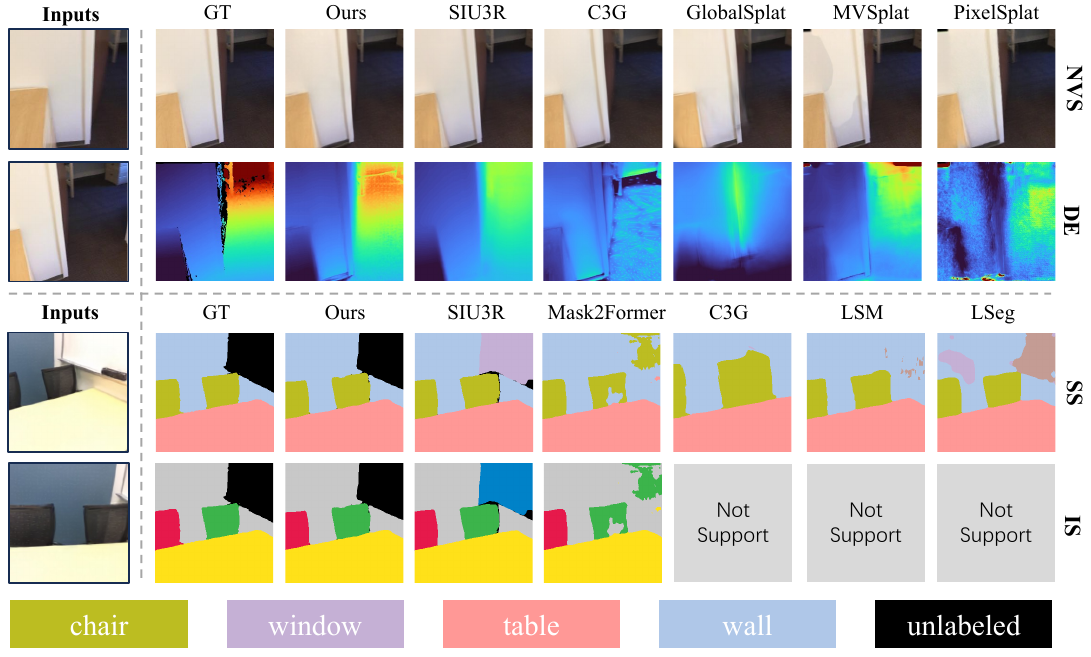}
    \caption{Qualitative comparisons of 3D reconstruction and scene understanding results.
    NVS: novel-view synthesis; DE: depth estimation; SS: semantic segmentation; IS: instance segmentation.}
    \label{fig:res-3dr}
\end{figure*}

\noindent\textbf{Visual Comparison.} 
Figure~\ref{fig:res-3dr} compares novel-view synthesis, depth estimation,
semantic segmentation, and instance segmentation. USTAG produces cleaner
surfaces and depth with sharper boundaries, while yielding more complete
semantic regions and better separation of adjacent instances. It therefore
preserves local detail while maintaining coherent geometry and understanding
across views.

\subsection{Ablation Studies}

\paragraph{Effect of T2G, GISTC, and CAGD.}
We take the same backbone~\cite{vggt-omega} with per-pixel DPT decoding as the baseline. Similar to pixel-wise methods, we decode Gaussians from image tokens (T2G), where each token explicitly covers an image region. However, instead of per-pixel DPT, T2G adopts the MLP decoder of query-based methods, decoupling the number of Gaussians per token from the number of pixels. Unlike query-based methods, the explicit region allows each token to be anchored at the centroid of its predicted 3D points, with the MLP predicting bounded offsets (Eq.~\ref{eq:final_gaussian_geometry}), thereby inheriting and refining the predicted geometry. As shown in Table~\ref{tab:component_ablation}, T2G decoding without GISTC and CAGD improves PSNR by 1.38 dB while using 75\% fewer Gaussians. However, redundancy still remains across views and in flat regions. Further uniformly reducing the number of Gaussians to 9K and 2K lowers PSNR by 1.34 and 2.26 dB, respectively. Under the same budgets, adding GISTC and CAGD improves PSNR by 0.93 and 1.05 dB over uniform allocation, respectively, and the AbsRel at 9K is even better than that of T2G at 32K.

\begin{table}[!htbp]
    \centering
    \small
    \setlength{\tabcolsep}{5pt}
    \begin{tabular}{lcc|c|cc}
    \toprule
    Decoder & GISTC & CAGD & \#Gauss & AbsRel$\downarrow$ & PSNR$\uparrow$ \\
    \midrule
    DPT & -- & -- & 131K & 0.096 & 26.35 \\
    T2G & \xmark & \xmark & 32K & 0.075 & 27.73 \\
    \midrule
    T2G & \xmark & \xmark & 9K & 0.089 & 26.39 \\
    T2G & \cmark & \cmark & $\sim$9K & 0.065 & 27.32 \\
    \midrule
    T2G & \xmark & \xmark & 2K & 0.133 & 25.47 \\
    T2G & \cmark & \cmark & $\sim$2K & 0.114 & 26.52 \\
    \bottomrule
    \end{tabular}
    \caption{\textbf{Ablation studies on T2G, GISTC, and CAGD.}}
    \label{tab:component_ablation}
\end{table}

\paragraph{Effect of Complexity Thresholds.}
Table~\ref{tab:ablation-threshold} analyzes the sensitivity to different
complexity thresholds. Increasing the thresholds reduces the average Gaussian
count from approximately 20K to 9K, while AbsRel, mIoU, and PQ remain largely
stable and PSNR decreases modestly from 27.70 to 27.32. We therefore adopt
the 9K configuration as the default.

\begin{table}[!htbp]
    \centering
    \scriptsize
    \setlength{\tabcolsep}{3.2pt}
    
    \resizebox{\columnwidth}{!}{
    \begin{tabular}{lc|cccc}
    \toprule
    Thresholds & \#Gauss
    & AbsRel$\downarrow$ & PSNR$\uparrow$ & mIoU$\uparrow$ & PQ$\uparrow$ \\
    \midrule
    \{0.25, 0.5, 1.0\}
    & $\sim$20K & 0.066 & 27.70 & 67.06 & 70.00 \\
    \{0.5, 1.0, 2.0\}
    & $\sim$16K & 0.065 & 27.50 & 67.13 & 69.33 \\
    \{1.0, 2.0, 3.0\}
    & $\sim$9K & 0.065 & 27.32 & 67.38 & 70.69 \\
    \bottomrule
    \end{tabular}
    }
    \caption{\textbf{Ablation on appearance-complexity thresholds.}}
    \label{tab:ablation-threshold}
\end{table}

\begin{table}[H]
    \centering
    \scriptsize
    \setlength{\tabcolsep}{3.2pt}
    
    \resizebox{\columnwidth}{!}{
    \begin{tabular}{l|cccccc}
    \toprule
    Method & AbsRel$\downarrow$ & PSNR$\uparrow$ & SSIM$\uparrow$ & mIoU$\uparrow$ & mAP$\uparrow$ & PQ$\uparrow$ \\
    \midrule
    w/o instance & 0.068 & 27.06 & 0.839 & 65.88 & 32.25 & 69.06 \\
    w/ instance & 0.065 & 27.32 & 0.852 & 67.38 & 33.82 & 70.69 \\
    \bottomrule
    \end{tabular}
    }
    \caption{\textbf{Ablation on instance constraints in GISTC.}}
    \label{tab:ablation-instance}
\end{table}

\FloatBarrier

\paragraph{Effect of Instance Constraints in GISTC.}
Table~\ref{tab:ablation-instance} ablates whether GISTC uses instance
identity as an additional consolidation constraint.
Compared with geometry-only merging, enforcing instance consistency
better preserves semantic and instance-level understanding.

\section{Conclusion}

We presented USTAG, a compact feed-forward framework for joint 3D reconstruction and scene understanding. USTAG consolidates geometrically nearby and instance-consistent cross-view observations into unified scene tokens and then adaptively allocates Gaussian counts and scale ranges according to local visual complexity, reducing redundancy at both the representation and primitive levels. On ScanNet, USTAG uses only about 9K Gaussians, approximately 7\% of those required by pixel-wise joint methods, while achieving competitive novel-view synthesis, more accurate geometry estimation, and stronger scene understanding, and it substantially outperforms compact query-based methods under equal or lower Gaussian budgets.

\section*{Acknowledgments}
This work was supported by the Shanghai Committee of Science and Technology (Grant No. 25511104302) and the National Natural Science Foundation of China (Grant Nos. U23A20343, W2521174, 62672185).

\bibliography{paper}

\begin{thebibliography}{31}
\providecommand{\natexlab}[1]{#1}

\bibitem[{An et~al.(2026)An, Jung, Kim, Kim, Jeon, Han, Fukuda, Narihira, Ko,
  Kim, Hong, Mitsufuji, and Kim}]{c3g}
An, H.; Jung, J.; Kim, M.; Kim, C.; Jeon, M.; Han, J.; Fukuda, K.; Narihira,
  T.; Ko, H.; Kim, J.; Hong, S.; Mitsufuji, Y.; and Kim, S. 2026.
\newblock Learning Compact 3D Representations from Feed-Forward Novel View
  Synthesis.
\newblock In \emph{Proceedings of the IEEE/CVF Conference on Computer Vision
  and Pattern Recognition}, 363--373.

\bibitem[{Charatan et~al.(2024)Charatan, Li, Tagliasacchi, and
  Sitzmann}]{pixelsplat}
Charatan, D.; Li, S.~L.; Tagliasacchi, A.; and Sitzmann, V. 2024.
\newblock pixelSplat: 3D Gaussian Splats from Image Pairs for Scalable
  Generalizable 3D Reconstruction.
\newblock In \emph{Proceedings of the IEEE/CVF Conference on Computer Vision
  and Pattern Recognition}, 19457--19467.

\bibitem[{Chen et~al.(2024)Chen, Xu, Zheng, Zhuang, Pollefeys, Geiger, Cham,
  and Cai}]{mvsplat}
Chen, Y.; Xu, H.; Zheng, C.; Zhuang, B.; Pollefeys, M.; Geiger, A.; Cham,
  T.-J.; and Cai, J. 2024.
\newblock MVSplat: Efficient 3D Gaussian Splatting from Sparse Multi-View
  Images.
\newblock In \emph{European Conference on Computer Vision}, 370--386. Springer.

\bibitem[{Chen et~al.(2022)Chen, Duan, Wang, He, Lu, Dai, and Qiao}]{adapter}
Chen, Z.; Duan, Y.; Wang, W.; He, J.; Lu, T.; Dai, J.; and Qiao, Y. 2022.
\newblock Vision Transformer Adapter for Dense Predictions.
\newblock \emph{arXiv preprint arXiv:2205.08534}.

\bibitem[{Cheng et~al.(2022)Cheng, Misra, Schwing, Kirillov, and
  Girdhar}]{mask2former}
Cheng, B.; Misra, I.; Schwing, A.~G.; Kirillov, A.; and Girdhar, R. 2022.
\newblock Masked-Attention Mask Transformer for Universal Image Segmentation.
\newblock In \emph{Proceedings of the IEEE/CVF Conference on Computer Vision
  and Pattern Recognition}, 1290--1299.

\bibitem[{Craig(2013)}]{app3}
Craig, A.~B. 2013.
\newblock \emph{Understanding Augmented Reality: Concepts and Applications}.
\newblock Newnes.

\bibitem[{Dai et~al.(2017)Dai, Chang, Savva, Halber, Funkhouser, and
  Nie{\ss}ner}]{scannet}
Dai, A.; Chang, A.~X.; Savva, M.; Halber, M.; Funkhouser, T.; and Nie{\ss}ner,
  M. 2017.
\newblock ScanNet: Richly-Annotated 3D Reconstructions of Indoor Scenes.
\newblock In \emph{Proceedings of the IEEE Conference on Computer Vision and
  Pattern Recognition}, 5828--5839.

\bibitem[{Fan et~al.(2024)Fan, Zhang, Cong, Wang, Li, Wen, Zhou, Kadambi, Wang,
  Xu et~al.}]{lsm}
Fan, Z.; Zhang, J.; Cong, W.; Wang, P.; Li, R.; Wen, K.; Zhou, S.; Kadambi, A.;
  Wang, Z.; Xu, D.; et~al. 2024.
\newblock Large Spatial Model: End-to-End Unposed Images to Semantic 3D.
\newblock \emph{Advances in Neural Information Processing Systems}, 37:
  40212--40229.

\bibitem[{Itkin et~al.(2026)Itkin, Issachar, Keypur, Chen, Chen, and
  Benaim}]{globalsplat}
Itkin, R.; Issachar, N.; Keypur, Y.; Chen, X.; Chen, A.; and Benaim, S. 2026.
\newblock GlobalSplat: Efficient Feed-Forward 3D Gaussian Splatting via Global
  Scene Tokens.
\newblock \emph{arXiv preprint arXiv:2604.15284}.

\bibitem[{Jiang et~al.(2025)Jiang, Mao, Xu, Lu, Ren, Jin, Xu, Yu, Pang, Zhao
  et~al.}]{anysplat}
Jiang, L.; Mao, Y.; Xu, L.; Lu, T.; Ren, K.; Jin, Y.; Xu, X.; Yu, M.; Pang, J.;
  Zhao, F.; et~al. 2025.
\newblock AnySplat: Feed-Forward 3D Gaussian Splatting from Unconstrained
  Views.
\newblock \emph{ACM Transactions on Graphics (TOG)}, 44(6): 1--16.

\bibitem[{Jiang et~al.(2024)Jiang, Yu, Xie, Li, Feng, Wang, Li, Lau, Gao, Yang
  et~al.}]{app2}
Jiang, Y.; Yu, C.; Xie, T.; Li, X.; Feng, Y.; Wang, H.; Li, M.; Lau, H.; Gao,
  F.; Yang, Y.; et~al. 2024.
\newblock VR-GS: A Physical Dynamics-Aware Interactive Gaussian Splatting
  System in Virtual Reality.
\newblock In \emph{ACM SIGGRAPH 2024 Conference Papers}, 1--1.

\bibitem[{Kerbl et~al.(2023)Kerbl, Kopanas, Leimk{\"u}hler, and
  Drettakis}]{3dgs}
Kerbl, B.; Kopanas, G.; Leimk{\"u}hler, T.; and Drettakis, G. 2023.
\newblock 3D Gaussian Splatting for Real-Time Radiance Field Rendering.
\newblock \emph{ACM Transactions on Graphics}, 42(4).

\bibitem[{Kuhn(1955)}]{hm}
Kuhn, H.~W. 1955.
\newblock The Hungarian Method for the Assignment Problem.
\newblock \emph{Naval Research Logistics Quarterly}, 2(1-2): 83--97.

\bibitem[{Li et~al.(2022)Li, Weinberger, Belongie, Koltun, and Ranftl}]{lseg}
Li, B.; Weinberger, K.~Q.; Belongie, S.; Koltun, V.; and Ranftl, R. 2022.
\newblock Language-Driven Semantic Segmentation.
\newblock In \emph{International Conference on Learning Representations}.

\bibitem[{Mildenhall et~al.(2021)Mildenhall, Srinivasan, Tancik, Barron,
  Ramamoorthi, and Ng}]{nerf}
Mildenhall, B.; Srinivasan, P.~P.; Tancik, M.; Barron, J.~T.; Ramamoorthi, R.;
  and Ng, R. 2021.
\newblock NeRF: Representing Scenes as Neural Radiance Fields for View
  Synthesis.
\newblock \emph{Communications of the ACM}, 65(1): 99--106.

\bibitem[{Radford et~al.(2021)Radford, Kim, Hallacy, Ramesh, Goh, Agarwal,
  Sastry, Askell, Mishkin, Clark et~al.}]{clip}
Radford, A.; Kim, J.~W.; Hallacy, C.; Ramesh, A.; Goh, G.; Agarwal, S.; Sastry,
  G.; Askell, A.; Mishkin, P.; Clark, J.; et~al. 2021.
\newblock Learning Transferable Visual Models from Natural Language
  Supervision.
\newblock In \emph{International Conference on Machine Learning}, 8748--8763.
  PMLR.

\bibitem[{Ren et~al.(2026)Ren, Tyszkiewicz, Huang, and Gojcic}]{tokengs}
Ren, J.; Tyszkiewicz, M.~J.; Huang, J.; and Gojcic, Z. 2026.
\newblock TokenGS: Decoupling 3D Gaussian Prediction from Pixels with Learnable
  Tokens.
\newblock In \emph{Proceedings of the IEEE/CVF Conference on Computer Vision
  and Pattern Recognition}, 15365--15375.

\bibitem[{Sheng et~al.(2025)Sheng, Deng, Zhang, Zhang, Hua, Zhang, and
  Ji}]{spatialsplat}
Sheng, Y.; Deng, J.; Zhang, X.; Zhang, Y.; Hua, B.; Zhang, Y.; and Ji, J. 2025.
\newblock SpatialSplat: Efficient Semantic 3D from Sparse Unposed Images.
\newblock In \emph{Proceedings of the IEEE/CVF International Conference on
  Computer Vision}, 26404--26414.

\bibitem[{Shorinwa et~al.(2024)Shorinwa, Tucker, Smith, Swann, Chen, Firoozi,
  Kennedy~III, and Schwager}]{app1}
Shorinwa, O.; Tucker, J.; Smith, A.; Swann, A.; Chen, T.; Firoozi, R.;
  Kennedy~III, M.; and Schwager, M. 2024.
\newblock Splat-MOVER: Multi-Stage, Open-Vocabulary Robotic Manipulation via
  Editable Gaussian Splatting.
\newblock \emph{arXiv preprint arXiv:2405.04378}.

\bibitem[{Sun et~al.(2026)Sun, Jiang, Liu, Nam, Kang, Wang, Sui, Su, Liu, Wang
  et~al.}]{uni3r}
Sun, X.; Jiang, H.; Liu, L.; Nam, S.; Kang, G.; Wang, X.; Sui, W.; Su, Z.; Liu,
  W.; Wang, X.; et~al. 2026.
\newblock Uni3R: Unified 3D Reconstruction and Semantic Understanding via
  Generalizable Gaussian Splatting from Unposed Multi-View Images.
\newblock In \emph{Proceedings of the IEEE/CVF Conference on Computer Vision
  and Pattern Recognition}, 33280--33290.

\bibitem[{Tian et~al.(2025)Tian, Tan, Gong, Xie, and Ma}]{uniforward}
Tian, Q.; Tan, X.; Gong, J.; Xie, Y.; and Ma, L. 2025.
\newblock UniForward: Unified 3D Scene and Semantic Field Reconstruction via
  Feed-Forward Gaussian Splatting from Only Sparse-View Images.
\newblock \emph{arXiv preprint arXiv:2506.09378}.

\bibitem[{Tian et~al.(2026)Tian, Wu, Wang, Ma, and Tan}]{groupforward}
Tian, Q.; Wu, Z.; Wang, X.; Ma, L.; and Tan, X. 2026.
\newblock GroupForward: Building Referable 3D Scenes via Instance-Grouped
  Feed-Forward Gaussian Splatting.
\newblock \emph{arXiv preprint arXiv:2608.17535}.

\bibitem[{Tong et~al.(2024)Tong, Zou, Tan, Gong, Qi, Zhang, Xie, and
  Ma}]{tong2024confusing}
Tong, K.; Zou, G.; Tan, X.; Gong, J.; Qi, Z.; Zhang, Z.; Xie, Y.; and Ma, L.
  2024.
\newblock Confusing Object Detection: A Survey.
\newblock \emph{Computers, Materials \& Continua}, 80(3): 3421--3461.

\bibitem[{Wang et~al.(2026)Wang, Chen, Zhang, Karaev, Sch\"onberger, Labatut,
  Bojanowski, Novotny, Vedaldi, and Rupprecht}]{vggt-omega}
Wang, J.; Chen, M.; Zhang, S.; Karaev, N.; Sch\"onberger, J.; Labatut, P.;
  Bojanowski, P.; Novotny, D.; Vedaldi, A.; and Rupprecht, C. 2026.
\newblock {VGGT}-$\Omega$.
\newblock In \emph{Proceedings of the IEEE/CVF Conference on Computer Vision
  and Pattern Recognition}, 21486--21499.

\bibitem[{Wang et~al.(2025)Wang, Chen, Zhang, Shi, Liu, and Zhuang}]{zpressor}
Wang, W.; Chen, D.~Y.; Zhang, Z.; Shi, D.; Liu, A.; and Zhuang, B. 2025.
\newblock ZPressor: Bottleneck-Aware Compression for Scalable Feed-Forward
  3DGS.
\newblock In \emph{Advances in Neural Information Processing Systems}.

\bibitem[{Xu et~al.(2025)Xu, Wei, Zhao, Li, Huang, Ji, and Liu}]{siu3r}
Xu, Q.; Wei, D.; Zhao, L.; Li, W.; Huang, Z.; Ji, S.; and Liu, P. 2025.
\newblock SIU3R: Simultaneous Scene Understanding and 3D Reconstruction Beyond
  Feature Alignment.
\newblock In \emph{Advances in Neural Information Processing Systems},
  volume~38, 110800--110830. Curran Associates, Inc.

\bibitem[{Ye et~al.(2024)Ye, Liu, Xu, Li, Pollefeys, Yang, and
  Peng}]{noposplat}
Ye, B.; Liu, S.; Xu, H.; Li, X.; Pollefeys, M.; Yang, M.-H.; and Peng, S. 2024.
\newblock No Pose, No Problem: Surprisingly Simple 3D Gaussian Splats from
  Sparse Unposed Images.
\newblock \emph{arXiv preprint arXiv:2410.24207}.

\bibitem[{Yeshwanth et~al.(2023)Yeshwanth, Liu, Nie{\ss}ner, and
  Dai}]{scannet++}
Yeshwanth, C.; Liu, Y.-C.; Nie{\ss}ner, M.; and Dai, A. 2023.
\newblock ScanNet++: A High-Fidelity Dataset of 3D Indoor Scenes.
\newblock In \emph{Proceedings of the IEEE/CVF International Conference on
  Computer Vision}, 12--22.

\bibitem[{Zhang et~al.(2026{\natexlab{a}})Zhang, Tan, Gong, Zhang, Ma, Xie, and
  Tan}]{s2gs}
Zhang, R.; Tan, Y.; Gong, J.; Zhang, Z.; Ma, L.; Xie, Y.; and Tan, X.
  2026{\natexlab{a}}.
\newblock S2GS: Streaming Semantic Gaussian Splatting for Online Scene
  Understanding and Reconstruction.
\newblock arXiv:2603.14232.

\bibitem[{Zhang et~al.(2026{\natexlab{b}})Zhang, Meng, Wu, and
  Ding}]{sparsesplat}
Zhang, Z.; Meng, X.; Wu, K.; and Ding, W. 2026{\natexlab{b}}.
\newblock SparseSplat: Towards Applicable Feed-Forward 3D Gaussian Splatting
  with Pixel-Unaligned Prediction.
\newblock In \emph{Proceedings of the IEEE/CVF Conference on Computer Vision
  and Pattern Recognition}, 5049--5058.

\bibitem[{Zhu et~al.(2026)Zhu, Guo, Lu, Shen, Wu, Hong, Cai, Zheng, Zhang, Xu,
  and Yu}]{zhu2026general}
Zhu, S.; Guo, C.; Lu, Y.; Shen, Z.; Wu, Y.; Hong, Y.; Cai, Y.; Zheng, M.;
  Zhang, Y.; Xu, L.; and Yu, J. 2026.
\newblock A General Framework for Gaussian Splatting-Based Human-Centric
  Volumetric Videos.
\newblock \emph{Visual Intelligence}, 4: 8.

\end{thebibliography}

\end{document}